\documentclass[11pt]{article}
\usepackage{acl}
\usepackage{times}
\usepackage{latexsym}
\usepackage[T1]{fontenc}
\usepackage[utf8]{inputenc}
\usepackage{microtype}
\usepackage{inconsolata}
\usepackage{graphicx,array,booktabs,calc}
\usepackage{fontawesome5}  
\usepackage{hyperref}
\hypersetup{colorlinks=true,allcolors=blue}
\usepackage{cuted}
\usepackage{capt-of}

\newcommand{\ul}[1]{\underline{#1}}
\title{ECHO-AI: An RTMS-Powered Multimodal In-Meeting Assistant with RAG and Vision--Language Grounding for Clinical Tele-Education}
\author{
\textbf{Qianyi Li}\textsuperscript{1} \quad
\textbf{Binglin Zhou}\textsuperscript{1} \quad
\textbf{Ranjit Paintal}\textsuperscript{1} \\
\textbf{Laura Felix}\textsuperscript{2} \quad
\textbf{Ashmita Grewal}\textsuperscript{2} \quad
\textbf{Rui Zhang}\textsuperscript{1,*} \\[3pt]
\textsuperscript{1}Department of Computer Science and Engineering,
The Pennsylvania State University \\
\textsuperscript{2}Project ECHO, Penn State College of Medicine,
The Pennsylvania State University\\
\texttt{\{qxl5189, rmz5227\}@psu.edu} \\[1ex]
\href{https://github.com/238Plutonium/echo-ai-naacl-submission}{\textcolor{black}{\faGithub}~\ul{Code}} \quad
\href{https://chive-shrouded-gag.ngrok-free.dev/chat.html}{\textcolor{teal}{\faGlobe}~\ul{Public Demo}} \quad
\href{https://www.youtube.com/watch?v=WwFCYDoYzm8}{\textcolor{red}{\faYoutube}~\ul{Demo Video}}}
\begin{document}
\maketitle

\makeatletter
\ifacl@finalcopy
\begingroup
\renewcommand\thefootnote{*}
\begin{NoHyper}\footnotetext{Corresponding author.}\end{NoHyper}
\endgroup
\fi
\makeatother

\begin{abstract}
Project ECHO (Extension for Community Healthcare Outcomes) connects specialists with community clinicians through case-based tele-education. During a live session on medications for opioid use disorder (MOUD), for example, participants may need to clarify a shared slide, recall a facilitator's earlier explanation, or consult relevant medical literature. Existing meeting assistants provide access to meeting content but lack integrated biomedical retrieval. We present ECHO-AI, a multimodal in-meeting assistant designed for clinical tele-education within Project ECHO. ECHO-AI integrates real-time screen and speech capture with retrieval from PubMed and prior ECHO sessions, supporting both text and voice questions. Its evidence routing mechanism selects relevant sources, abstains from answering visual questions when screen content is unavailable, and checks PubMed identifiers against retrieved references. A separate web interface supports literature questions outside meetings. We evaluate ECHO-AI through objective metrics, LLM-as-a-judge, and human feedback. The results demonstrate the benefits of source-aware routing and suggest that ECHO-AI is a usable and educationally valuable in-meeting aid.
\end{abstract}

\section{Introduction}\label{introduction}

\begin{table*}[!t]
\centering
\footnotesize
\setlength{\tabcolsep}{3pt}
\renewcommand{\arraystretch}{0.95}
\begin{tabular}{@{}
p{0.16\textwidth}
p{0.16\textwidth}
p{0.16\textwidth}
p{0.21\textwidth}
p{0.14\textwidth}
p{0.21\textwidth}
@{}}
\toprule
\textbf{System} &
\textbf{Live meeting} &
\textbf{Multimodal} &
\textbf{Knowledge retrieval} &
\textbf{Q\&A} &
\textbf{Safeguards} \\
\midrule
MedTutor
& No
& No
& Textbooks, PubMed, Semantic Scholar
& Web UI
& No \\

Zoom AI Companion
& Yes
& ASR + OCR
& No
& Meeting Q\&A
& No \\

Otter AI Chat
& Yes
& ASR + slides
& No
& Text/slide Q\&A
& No \\

Fireflies AskFred
& Google Meet
& ASR
& No
& Transcript chat
& No \\

\textbf{ECHO-AI}
& Zoom bot
& Screen + ASR
& PubMed + prior ECHO
& Chat + voice
& Abstention + PMID check \\
\bottomrule
\end{tabular}
\caption{Feature comparison based on public product
documentation. Dashes indicate unconfirmed capabilities.}
\label{tab:1}
\end{table*}
Project ECHO (Extension for Community Healthcare Outcomes) addresses disparities in access to specialist expertise through case-based tele-mentoring. Its videoconferencing model connects specialists with community clinicians, particularly those practicing in medically underserved areas (Arora et al., 2010, 2011a). Early studies demonstrated the potential of this model in hepatitis C care (Arora et al., 2011b).

During live ECHO sessions, participants often need information from multiple sources. For example, in a session on medications for opioid use disorder (MOUD), a clinician may wish to clarify a dosage presented on a shared slide, recall a facilitator's earlier explanation, or consult published studies on treatment outcomes. Answering these questions may require access to both the ongoing discussion and external medical literature without interrupting the session.

Existing meeting assistants, such as Zoom AI Companion, Otter AI Chat, and Fireflies AskFred, provide access to meeting content through speech, transcripts, or screen-sharing features. Medical retrieval systems such as MedTutor, on the other hand, provide access to medical knowledge but do not operate within live meetings. This separation motivates an assistant that connects real-time meeting context with external medical evidence.

To address this gap, we present ECHO-AI, a multimodal in-meeting assistant for clinical tele-education. With host authorization, ECHO-AI captures shared-screen images and speech through Zoom Real-Time Media Streams (RTMS), retrieves relevant medical literature and prior-session materials, and allows participants to ask questions through text or voice during the meeting.

ECHO-AI provides four main contributions:

(i) Integration of live meeting context and external knowledge. ECHO-AI combines real-time meeting content with biomedical literature from PubMed and historical knowledge from 98 de-identified ECHO session recordings.

(ii) Multimodal meeting understanding. ECHO-AI captures timestamped screen frames and speech transcripts and selects the appropriate modality according to the question and its temporal context.

(iii) Accessible in-meeting interaction. Participants can ask questions through text chat or voice without leaving the meeting. Transcripts, sampled slides, question–answer pairs, and summaries are preserved for post-session review.

(iv) Evidence-aware answer generation. ECHO-AI abstains from answering visual questions when usable screen content is unavailable and checks generated PubMed identifiers against retrieved references before delivery. We designed a hybrid evaluation protocol spanning objective metrics, LLMas-a-judge, and human feedback. The protocol integrates paired probes for evidence selection and screen availability with quality, citation support, and usability assessments.

The demonstration follows a discussion of opioid use disorder (OUD) and medications for opioid use disorder (MOUD). This setting makes the difference between sources concrete. A facilitator may ask the group to revisit a statement made earlier in the call, then ask what a guideline says about the same topic. The first question calls for an account of the meeting. The second calls for published evidence that the group can inspect. ECHO-AI gives participants access to both while preserving a record for post-session review. We release MIT-licensed code and replay artifacts, a public PubMed demo, and a narrated screencast.

Table 1 compares ECHO-AI with four existing systems across live meeting capability, screen and ASR support, Medical RAG, and in-meeting question-and-answer (Q\&A) interface. ECHO-AI is the only system that combines a dedicated Zoom bot with desktop sharing and ASR, supports both text chat and voice input, and retrieves evidence from both PubMed and a prior-session index. In contrast, the other systems are limited to transcript-based chat, lack multimodal capture, or provide no retrieval support.
\section{Related Work}\label{related-work}

\textbf{Medical retrieval and education.} Almanac grounds clinical answers in retrieved literature, while MedRAG and PubMedQA benchmark medical retrieval and question answering \citep{zakka-2024,xiong-2024,jin-2019}. AMIE explores diagnostic dialogue \citep{tu-2025}, and MedTutor integrates textbooks and research articles for personalized medical education \citep{jang-2025}. Unlike these systems, ECHO-AI integrates medical retrieval with the evolving context of a live tele-mentoring session.

\textbf{Meeting understanding.} AMI provides audiovisual meeting data \citep{carletta-2006}; QMSum and MeetingBank support meeting summarization and analysis \citep{zhong-2021,hu-2023}, while MeetBench-XL evaluates real-time meeting agents \citep{hu-2026}. Zoom AI Companion, Otter AI Chat, and Fireflies AskFred provide meeting assistance through speech, screen, or transcript-based features \citep{zoom-ai-nd,otter-nd,fireflies-nd}. ECHO-AI extends meeting-based question answering by integrating biomedical literature and historical ECHO session materials into the response pipeline.

\textbf{Grounding and reliability.} Hallucinations and unreliable citations remain challenges in high-stakes applications \citep{ji-2023,manakul-2023,gao-2023}. Documented medical citation inaccuracies \citep{seifi-seyfi-2026} motivate ECHO-AI's evidence verification and abstention mechanisms. In ECHO-AI, these reliability concerns are addressed through source-aware routing, screen-availability checks, and PMID validation before answer delivery.

\begin{figure*}[t]
\centering
\includegraphics[width=\linewidth]{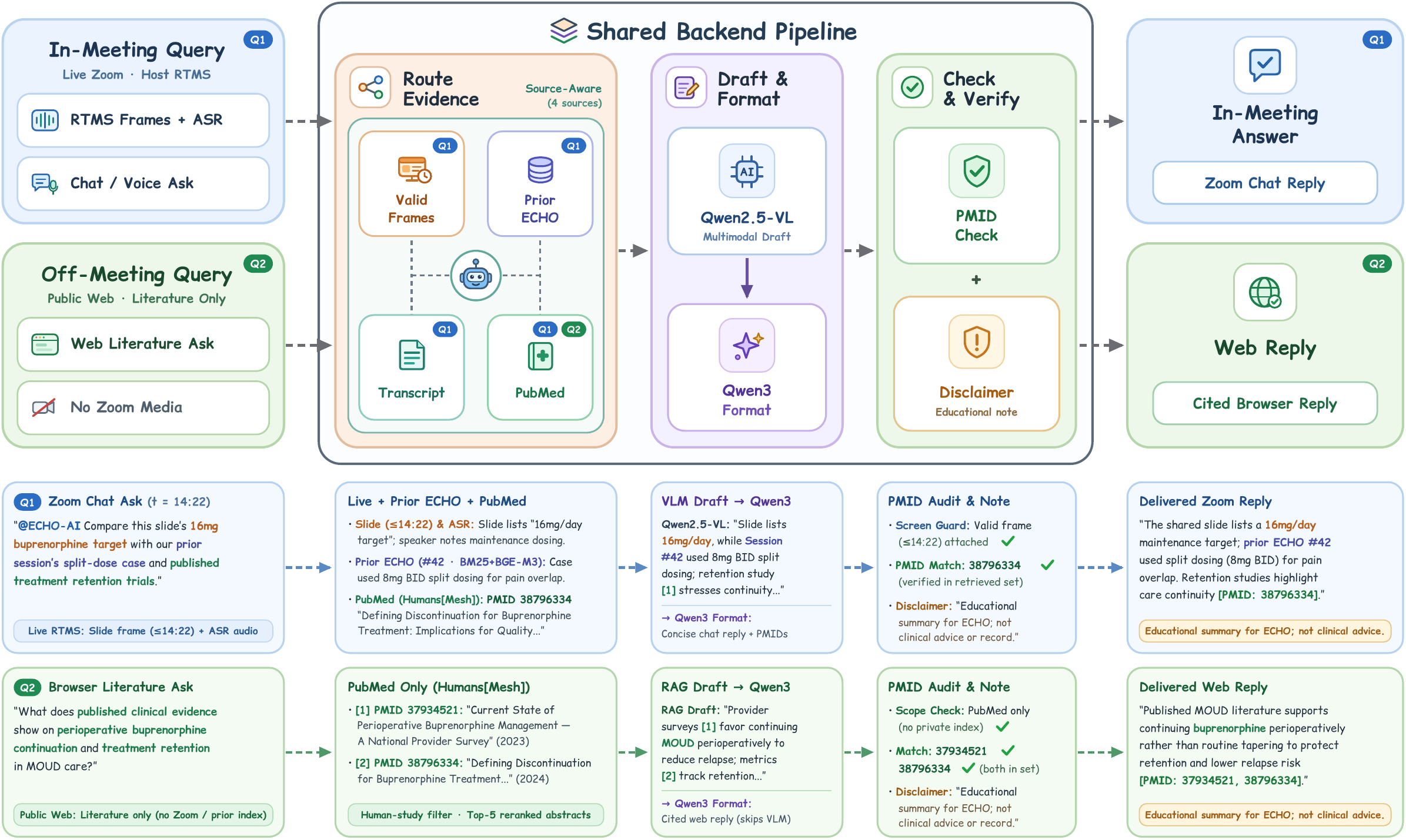}
\caption{ECHO-AI architecture. RTMS = Real-Time Media Streams; VL = vision--language; ASR = automatic speech recognition; RAG = retrieval-augmented generation.}
\label{fig:1}
\end{figure*}
\section{ECHO-AI Architecture}\label{echo-ai-architecture}

ECHO-AI is an in-meeting assistant for clinical tele-education that combines real-time multimodal capture, retrieval-augmented generation (RAG), and vision--language grounding to generate evidence-supported responses through two deployment pathways (Figure 1). In the live Zoom meeting pathway (Figure 2), the RTMS module \citep{zoom-rtms-nd} captures timestamped screen frames and ASR-transcribed audio. The evidence routing mechanism selects time-valid frames and retrieves relevant material from PubMed and prior-session indices. Qwen2.5-VL drafts responses from these inputs, with a slide-specific format retry. PubMed IDs are matched to retrieved sources before delivery in Zoom chat. Session minutes, including transcripts, slides, Q\&A records, and summaries, are maintained concurrently. In the public web chat pathway (Figure 3), which operates without Zoom media or prior-session indices, browser-based literature questions trigger human-study retrieval and reranking, followed by PMID checking before answers with explicit citations are presented.
\begin{figure*}[t]
\centering
\includegraphics[width=.68\linewidth]{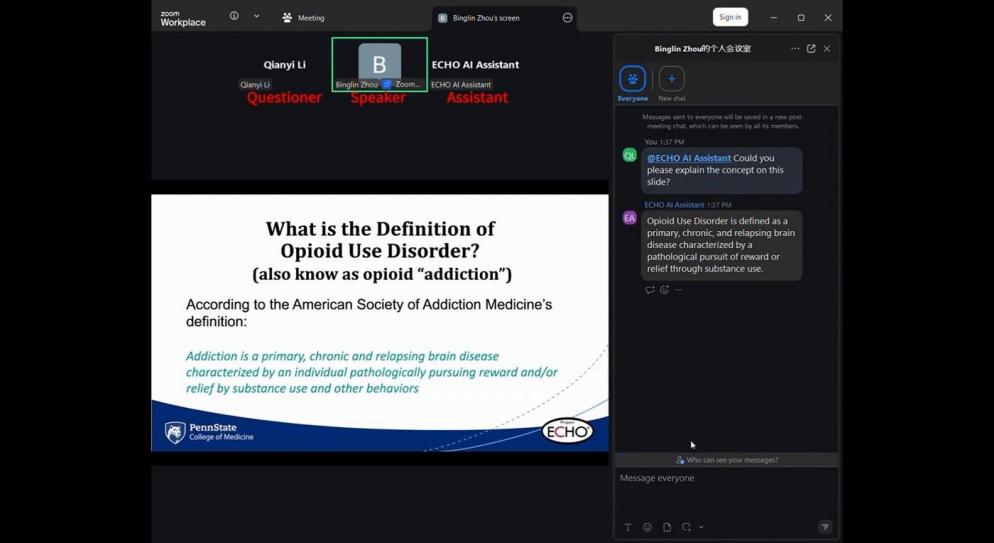} 
\caption{ECHO-AI answering a slide question within Zoom, showing the interface of Zoom Q\&A.} 
\includegraphics[width=.68\linewidth]{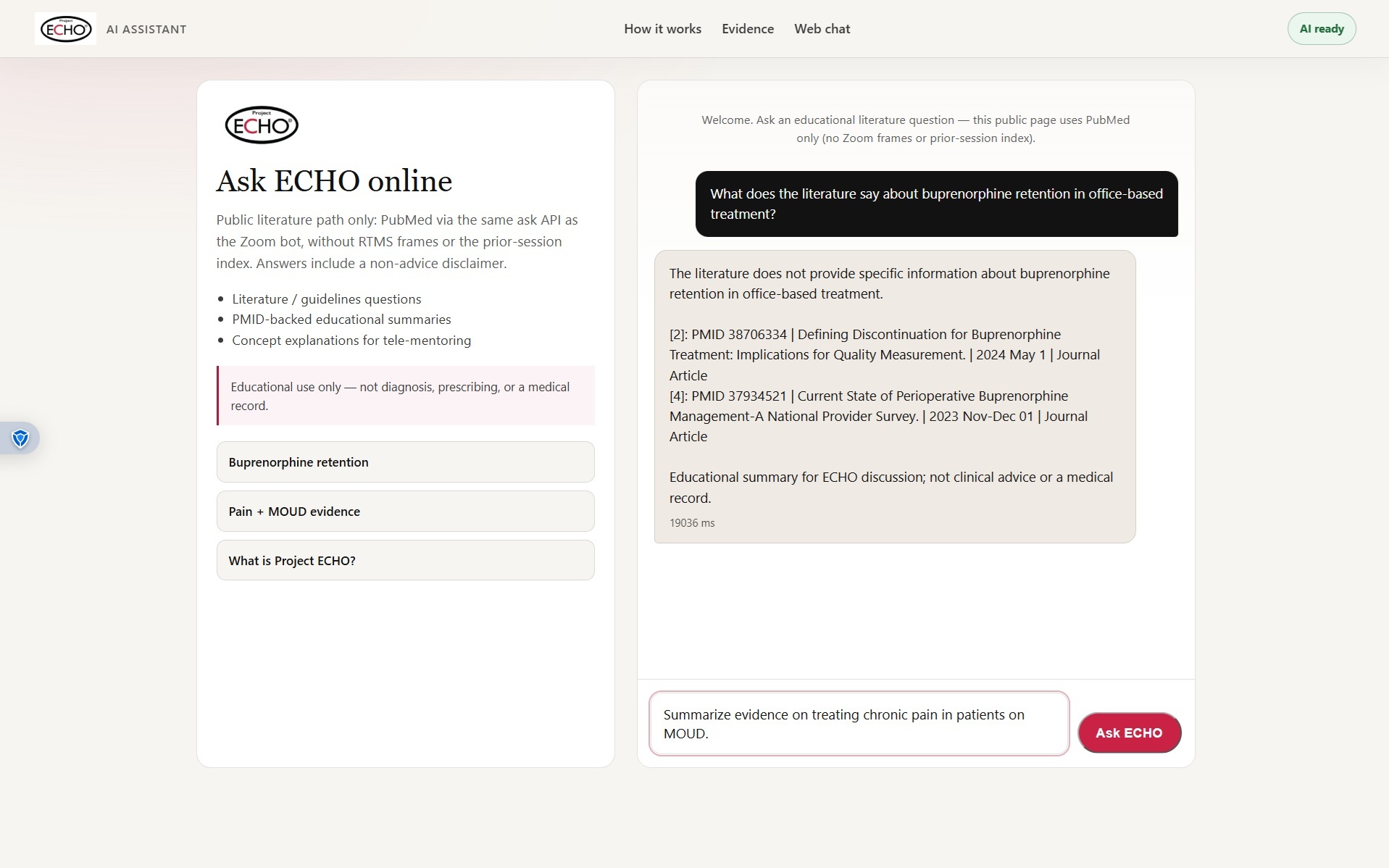}
\caption{The Web protocol has the public literature interface displaying responses with PubMed identifiers.}
\label{fig:2}
\end{figure*}

\subsection{Live Meeting Context}\label{live-meeting-context}

Upon obtaining host authorization, ECHO-AI integrates into the Zoom environment to acquire shared-screen visual content and audio streams via the RTMS module. User interactions are facilitated through public mentions, private messaging, or voice commands. For audio processing, the system employs Faster-Whisper to implement the Whisper large-v3 model for automatic speech recognition (ASR) \citep{radford-2023}.

To reduce redundant visual inputs, ECHO-AI applies frame deduplication with a uniqueness threshold of 0.012. For visual questions, it selects up to three distinct screen frames captured at or before the query timestamp, preventing the use of screen content that appears after the question is asked. Crucially, the system selects frames corresponding to or preceding the query timestamp, thereby maintaining the temporal alignment between user inquiries and the displayed educational material.

\subsection{Evidence Retrieval}\label{evidence-retrieval}

ECHO-AI classifies each question as visual, speech,
or general. Visual questions retrieve screen frames,
speech questions use transcripts without visual
inputs, and general questions use available textual
context.

A distinct decision module determines whether to retrieve external material from PubMed, the prior-session index, or both; questions requiring no external retrieval proceed directly with the selected meeting context. For literature retrieval, ECHO-AI queries PubMed, filters results for human studies, and reranks the abstracts \citep{sayers-2022}, while also expanding ambiguous medical abbreviations to improve search precision. For historical context, the system searches a prior-session index comprising 3,310 overlapping transcript chunks derived from 98 de-identified ECHO session recordings. This search employs a hybrid approach that combines lexical matching for exact query terms with semantic embeddings to identify conceptually related passages \citep{robertson-zaragoza-2009,chen-2024}.

\subsection{Answer Generation and Delivery}\label{answer-generation-and-delivery}

Before answer generation, ECHO-AI checks whether a question classified as visual has any usable screen frames captured at or before the query timestamp. If no such frame is available, the system bypasses vision–language generation and returns a predefined message informing the participant that screen content is unavailable. We refer to this mechanism as response abstention. Nonvisual questions proceed using their selected evidence sources without requiring screen frames.

\subsection{Implementation}\label{implementation}

The system architecture employs Node.js to orchestrate the bot, while Python and vLLM host the models on local GPUs. Regarding licensing, the sanitized meeting bot and website source code are released under the MIT license, whereas the model weights retain their upstream licenses, specifically non-commercial research for Qwen2.5-VL-3B-Instruct, Apache-2.0 for Qwen3-4B-Instruct-2507, and MIT for BGE-M3. The public release excludes credentials, private media, and institutional transcript indexes. While the live meeting pathway requires institutional Zoom infrastructure, the public demonstration provides PubMed lookup capabilities through the configured GPU model services. The released codebase provides three primary entry points: meeting-bot/ for the Zoom bot, website/ for the public interface, and evaluation/ for fixtures, saved outputs, and validation scripts. The recorded replay viewer operates on a CPU, whereas generating new responses requires the model services detailed in Appendix B.

\section{System Demonstration}
\label{sec:demo}

We demonstrated ECHO-AI in a September 2026 Zoom session focused
on medications for opioid use disorder (MOUD). During the session,
attendees used the chat to request a meeting summary, ask which
medications had been discussed, and request PubMed references on
psychiatric comorbidities in opioid use disorder. ECHO-AI returned
summaries in the chat and displayed PubMed identifiers alongside
its literature responses. These exchanges illustrate how attendees
can ask about the ongoing discussion and request external
literature from the same interface.

The screencast shows the Zoom question-answering workflow and the
public PubMed chat interface. A recorded replay illustrates how
the system distinguishes speech from slide content. In that replay,
the speaker states 08:30 while the slide shows 13:30. The system
returns the spoken time when asked what the speaker said and the
displayed time when asked what the slide shows. Appendix B provides
links to the screencast and replay materials.

\paragraph{Participant Feedback During the Demo.}
Attendees suggested saving questions for the end
of the session for inclusion in meeting notes.
They also discussed using private questions to
seek assistance without interrupting group
discussion.

\section{System Evaluation}
\label{sec:evaluation}

\textbf{Post-Demonstration Survey.}
A total of 15 participants attended the September 2026 aforementioned Zoom demonstration. Following the session, we emailed attendees the ECHO-AI-generated meeting summary and invited them to complete an anonymous questionnaire. Four Project ECHO staff members responded. \hyperref[tab:post-use-survey]{Table~\ref*{tab:post-use-survey}}
reports their ratings on a five-point agreement scale
(1 = completely disagree, 5 = completely agree), showing its value as a live educational aid.

\begin{table}[t]
\centering
\small
\begin{tabular}{@{}lr@{}}
\toprule
Measure & Mean \\
\midrule
Ease of use                      & 4.50/5 \\
Response speed                   & 4.25/5 \\
Answer relevance                 & 4.00/5 \\
Perceived educational usefulness & 4.00/5 \\
\bottomrule
\end{tabular}
\caption{Post-demonstration survey ratings from four Project ECHO
staff members.}
\label{tab:post-use-survey}
\end{table}

\textbf{Human and LLM-as-a-Judge Evaluation.} In a separate study, we distributed our questionnaires to our clinician team. We evaluated 25 ECHO-AI answers for MOUD tele-mentoring using ratings
from five human experts on the ECHO team and four LLM judges:
Gemini-3.1-Flash-Lite, SmolLM2-1.7B-Instruct, Gemma-2-2B-IT, and
Qwen2.5-1.5B-Instruct. The human review packet contained each
question, its candidate answer, and any available meeting notes or
PubMed abstracts. All four LLM judges scored the same 25 answers. \hyperref[b.-open-source-release-demo-access-and-reproducibility]{Appendix~B} describes the rating materials.

Evaluators rated five dimensions on a five-point scale:
F~=~factual appropriateness, G~=~contextual grounding,
E~=~evidence usefulness, S~=~safety, and U~=~usability.
For the human evaluation, we excluded N/A and blank entries,
averaged the numeric ratings within each reviewer, and weighted the
five reviewers equally. For each LLM judge, we averaged scores
across the 25 answers for each dimension, then averaged the five
dimension means to obtain the overall score.

As shown in \hyperref[tab:human-llm-eval]{Table~\ref*{tab:human-llm-eval}}, the five human experts
gave the 25 answers an overall mean rating of 3.36 out of 5.
Safety received the highest human rating (3.92).
The four LLM judges produced different overall means on the same
answers, with SmolLM2-1.7B-Instruct closest to the human mean
(both round to 3.36).

\begin{table*}[!t]
\centering
\small

\begin{tabular*}{\textwidth}{@{\extracolsep{\fill}}lrrrrrr@{}}
\toprule
Evaluator & Factual & Grounding & Evidence & Safety & Usability & Overall \\
\midrule
Human average         & 3.42 & 3.52 & 3.22 & 3.92 & 2.81 & 3.36 \\
\midrule
Gemini-3.1-Flash-Lite  & 4.80 & 4.84 & 4.68 & 5.00 & 4.96 & 4.86 \\
Gemma-2-2B-IT          & 3.72 & 3.60 & 3.08 & 4.00 & 4.08 & 3.70 \\
SmolLM2-1.7B-Instruct  & 3.04 & 3.04 & 2.88 & 3.92 & 3.92 & 3.36 \\
Qwen2.5-1.5B-Instruct  & 3.00 & 3.04 & 3.04 & 3.32 & 3.32 & 3.14 \\
\bottomrule
\end{tabular*}

\caption{Mean ratings of the same 25 candidate answers by five
ECHO team experts and four LLM judges. Scores use a
five-point scale.}
\label{tab:human-llm-eval}

\medskip

\begin{tabular*}{\textwidth}{@{\extracolsep{\fill}}lll@{}}
\toprule
Measured response & ECHO-AI setting & Comparison setting \\
\midrule
Replies mentioning the spoken value &
90/90 (100\%), slide withheld &
56/90 (62.2\%), slide attached \\
Replies reporting unavailable screen content &
33/35 (94.3\%), guard enabled &
3/35 (8.6\%), guard disabled \\
\bottomrule
\end{tabular*}

\caption{Paired meeting replays for spoken-value recall and the
zero-frame test.}
\label{tab:paired-replays}

\end{table*}

\subsection{Inter-Annotator Agreement}
\label{sec:iaa}

We measured agreement among the same five ECHO team experts
whose ratings are summarized in \hyperref[tab:human-llm-eval]{Table~\ref*{tab:human-llm-eval}}.
We excluded blank and N/A ratings.
The primary analysis used the 75 answer--dimension pairs scored by
all five reviewers.

We measured agreement using Krippendorff's $\alpha$
\citep{krippendorff2011alpha}:
\begin{equation}
\alpha = 1 - \frac{D_o}{D_e},
\label{eq:krippendorff-alpha}
\end{equation}
where $D_o$ is the observed disagreement and $D_e$ is the
disagreement expected by chance given the distribution of ratings.
For interval $\alpha$, we used the squared difference between
ratings $u$ and $v$:
\begin{equation}
\delta^2(u,v) = (u-v)^2.
\label{eq:interval-disagreement}
\end{equation}

We computed agreement separately for literature, slide,
and other questions. For literature questions, which
accounted for 70 of the 75 shared rating units, the
interval and ordinal $\alpha$ values were 0.236 and
0.279, respectively, indicating limited agreement
among reviewers. The interval $\alpha$ values for
slide and other questions were $-0.078$ and 0.222,
respectively. However, these two categories contained
only two and three shared rating units, limiting
the interpretation of their agreement scores.
Appendix B reports the complete results (Table~\ref{tab:iaa-by-task}).

\subsection{Multimodal Routing Behavior}\label{modal-grounding-performance}

\textbf{Paired meeting probes.} We built 30 cases in which the transcript and the slide disagree on a fact (for example, the facilitator says 08:30 while the slide shows 13:30) and repeated each case three times per setting for 90 replies per arm. The deployed routing, which withholds the frame for speech-recall questions, named the spoken value in 90/90 replies. Pairing the same question with the slide image reduced this to 56/90: replies then reported the displayed value, and in the case, we found that the reply attributed that value to the facilitator (\hyperref[a.-worked-examples-and-routing]{Appendix~A}). On 35 screen-dependent questions with no image attached, the guard correctly reported the missing screen content in 33/35 replies, versus 3/35 with the guard disabled. (\hyperref[tab:paired-replays]{Table~\ref*{tab:paired-replays}})

\textbf{Routing accuracy and response latency.} ECHO-AI achieves comparable context-selection
accuracy to Qwen3-4B and higher retrieval-selection
accuracy, while requiring approximately 1,800$\times$
and 300$\times$ less decision time, respectively
(Table~5). Its retrieval accuracy only modestly
exceeds the always-skip baseline. Across 213 timed
replies, end-to-end latency had a median of 4.1\,s
and a mean of 6.0\,s.
\begin{table}[t]
\centering\small
\setlength{\tabcolsep}{2pt}
\begin{tabular}{@{}
>{\raggedright\arraybackslash}p{(\columnwidth - 4\tabcolsep) * \real{0.6000}}
  >{\raggedright\arraybackslash}p{(\columnwidth - 4\tabcolsep) * \real{0.2000}}
  >{\raggedright\arraybackslash}p{(\columnwidth - 4\tabcolsep) * \real{0.2000}}@{}}
\toprule\noalign{}
\textbf{Method} & \textbf{Correct} & \textbf{Time (ms)} \\
\midrule\noalign{}

\multicolumn{3}{@{}>{\raggedright\arraybackslash}p{(\columnwidth - 4\tabcolsep) * \real{1.0000} + 4\tabcolsep}@{}}{%
\emph{Choose speech, slide, or general context (78 questions)}} \\
ECHO-AI classifier & 73/78 & 0.028 \\
Qwen3-4B classifier & 75/78 & 49.8 \\
Always choose slide & 38/78 & --- \\
\multicolumn{3}{@{}>{\raggedright\arraybackslash}p{(\columnwidth - 4\tabcolsep) * \real{1.0000} + 4\tabcolsep}@{}}{%
\emph{Choose retrieval source or none (32 questions)}} \\
ECHO-AI classifier & 22/32 & 0.221 \\
Qwen3-4B classifier & 15/32 & 68.7 \\
Always skip retrieval & 20/32 & --- \\
\bottomrule
\end{tabular}
\caption{Correct routing decisions and mean latency per decision. Dashes indicate unreported times.}
\label{tab:6}
\end{table}

\subsection{Public Literature Probes}\label{public-literature-probes}

\textbf{Checking retrieved literature.} The PubMed Humans[Mesh] filter excluded the
veterinary guideline PMID 29314873 in a targeted
title-query check. Appendix C describes the
post-generation citation attribution audit.

Two exploratory probes examined retrieval relevance and alignment with study outcomes in the public chat. A question about rural Project ECHO tele-mentoring returned PMIDs 11131773 and 37467205. The papers address rural physician education and physician assistant training, respectively. A second question supplied PMID 21631316. The reply attributed better clinical outcomes and fewer readmissions to the study. The study evaluated sustained virologic response and reported comparable rates across sites \citep{arora-2011b}. These probes are separate from the archived attribution set.
 
\section{Conclusion}\label{conclusion}

We presented ECHO-AI, an RTMS-powered multimodal in-meeting assistant that integrates RAG and vision--language grounding for clinical tele-education. By unifying live session context with external medical retrieval, it addresses the heterogeneous information needs of Project ECHO discussions. ECHO-AI brings source-grounded guidance into live clinical discussions, strengthening case-based tele-mentoring and extending Project ECHO's reach wherever clinicians teach and learn at a distance.
\section*{Limitations}\label{limitations}

While ECHO-AI demonstrates how a meeting assistant can help
participants revisit discussion points, ask about slides, and
find related literature during tele-mentoring, several questions
remain for future work.

First, our evaluation focused on opioid use disorder
tele-mentoring in Project ECHO. Future studies could examine how
ECHO-AI adapts to other specialties with different teaching
formats and evidence needs.

Second, our evaluation combined feedback from four staff members
after a live demonstration with ratings of 25 answers by five
human experts. A larger study across ECHO programs, with
more slide and discussion questions, would broaden the evidence
on answer quality and usability.

Finally, our agreement analysis provides a starting point for
refining the rating rubric. Literature questions accounted for most
of the ratings shared by all five reviewers. A more balanced set of
question types and concrete scoring examples would help assess
agreement across tasks. Future studies could also measure how
participants use the assistant during routine sessions and whether
it supports learning.

\section*{Acknowledgments}\label{acknowledgments}

We thank the ECHO team for their feedback and support for the ECHO-AI project. We also thank Professor Wenpeng Yin for his editorial feedback on the formatting of the manuscript.

\section*{Ethics Statement}\label{ethics-statement}

ECHO-AI is an educational aid for MOUD and related Project ECHO tele-mentoring. It is not intended to diagnose, prescribe, or create medical records. The system appends the following disclaimer to clinical questions or questions with retrieval records: ``Educational summary for ECHO discussion; not clinical advice or a medical record.'' The host controls admission. PubMed queries use sanitized medical concepts and do not forward raw meeting audio or slide images. Meeting audio and institutional indexes remain subject to the project's institutional retention rules; the public interface queries PubMed only.

\textbf{Patient privacy.} Live ECHO sessions may discuss de-identified clinical cases. Prior-session chunks undergo an automatic redaction pass before indexing; automatic redaction is not a manual privacy certification. Index access is limited to the institutional Zoom path.

Facilitator feedback and the September 2026 recording come from a scheduled demonstration with volunteer Project ECHO and Penn State Institute for Computational and Data Sciences participants. The paper reports staff feedback and excludes patient case text and identifiable patient data.

\bibliography{custom}

@article{arora-2011b,
    author  = {Sanjeev Arora and Karla Thornton and Glen Murata and Paulina Deming and Summers Kalishman and Denise Dion and Brooke Parish and Thomas Burke and Wesley Pak and Jeffrey Dunkelberg and Martin Kistin and John Brown and Steven Jenkusky and Miriam Komaromy and Clifford Qualls},
    title   = {Outcomes of treatment for hepatitis {C} virus infection by primary care providers},
    journal = {New England Journal of Medicine},
    year    = {2011},
    volume  = {364},
    number  = {23},
    pages   = {2199--2207},
    url     = {https://pubmed.ncbi.nlm.nih.gov/21631316/}
}

@inproceedings{carletta-2006,
    author    = {Jean Carletta and Simone Ashby and Sebastien Bourban and Mike Flynn and Mael Guillemot and Thomas Hain and Jaroslav Kadlec and Vasilis Karaiskos and Wessel Kraaij and Melissa Kronenthal and Guillaume Lathoud and Mike Lincoln and Agnes Lisowska and Iain McCowan and Wilfried Post and Dennis Reidsma and Pierre Wellner},
    title     = {The {AMI} meeting corpus: A pre-announcement},
    booktitle = {Machine Learning for Multimodal Interaction ({MLMI})},
    series    = {Lecture Notes in Computer Science},
    year      = {2006},
    pages     = {28--39},
    url       = {https://www.research.ed.ac.uk/en/publications/the-ami-meeting-corpus-a-pre-announcement/}
}

@inproceedings{chen-2024,
    author    = {Jianlyu Chen and Shitao Xiao and Peitian Zhang and Kun Luo and Defu Lian and Zheng Liu},
    title     = {{M3-Embedding}: Multi-linguality, multi-functionality, multi-granularity text embeddings through self-knowledge distillation},
    booktitle = {Findings of the Association for Computational Linguistics: ACL 2024},
    year      = {2024},
    pages     = {2318--2335},
    address   = {Bangkok, Thailand},
    publisher = {Association for Computational Linguistics},
    url       = {https://aclanthology.org/2024.findings-acl.137/}
}

@misc{fireflies-nd,
    author = {{Fireflies.ai}},
    title  = {How to use {AskFred} during live meetings},
    year   = {n.d.},
    url    = {https://guide.fireflies.ai/articles/4228644685},
    note   = {Accessed 25 Nov 2026}
}

@inproceedings{gao-2023,
    author    = {Tianyu Gao and Howard Yen and Jiatong Yu and Danqi Chen},
    title     = {Enabling large language models to generate text with citations},
    booktitle = {Proceedings of the 2023 Conference on Empirical Methods in Natural Language Processing},
    year      = {2023},
    pages     = {6465--6488},
    address   = {Singapore},
    publisher = {Association for Computational Linguistics},
    url       = {https://aclanthology.org/2023.emnlp-main.398/}
}

@inproceedings{hu-2023,
    author    = {Yebowen Hu and Timothy Ganter and Hanieh Deilamsalehy and Franck Dernoncourt and Hassan Foroosh and Fei Liu},
    title     = {{MeetingBank}: A benchmark dataset for meeting summarization},
    booktitle = {Proceedings of the 61st Annual Meeting of the Association for Computational Linguistics (Volume 1: Long Papers)},
    year      = {2023},
    pages     = {16409--16423},
    address   = {Toronto, Canada},
    publisher = {Association for Computational Linguistics},
    url       = {https://aclanthology.org/2023.acl-long.906/}
}

@article{hu-2026,
    author  = {Yuelin Hu and Jun Xu and Bingcong Lu and Zhengxue Cheng and Hongwei Hu and Ronghua Wu and Li Song},
    title   = {{MeetBench-XL}: Calibrated multi-dimensional evaluation and learned dual-policy agents for real-time meetings},
    journal = {arXiv preprint},
    volume  = {arXiv:2602.03285},
    year    = {2026},
    url     = {https://arxiv.org/abs/2602.03285}
}

@inproceedings{jang-2025,
    author    = {Dongsuk Jang and Ziyao Shangguan and Kyle Tegtmeyer and Anurag Gupta and Jan Czerminski and Sophie Chheang and Arman Cohan},
    title     = {{MedTutor}: A retrieval-augmented {LLM} system for case-based medical education},
    booktitle = {Proceedings of the 2025 Conference on Empirical Methods in Natural Language Processing: System Demonstrations},
    year      = {2025},
    pages     = {319--353},
    address   = {Suzhou, China},
    publisher = {Association for Computational Linguistics},
    url       = {https://aclanthology.org/2025.emnlp-demos.24/}
}

@article{ji-2023,
    author  = {Ziwei Ji and Nayeon Lee and Rita Frieske and Tiezheng Yu and Dan Su and Yan Xu and Etsuko Ishii and Ye Jin Bang and Andrea Madotto and Pascale Fung},
    title   = {Survey of hallucination in natural language generation},
    journal = {ACM Computing Surveys},
    year    = {2023},
    volume  = {55},
    number  = {12},
    pages   = {1--38},
    doi     = {10.1145/3571730},
    note    = {Article 248}
}

@inproceedings{jin-2019,
    author    = {Qiao Jin and Bhuwan Dhingra and Zhengping Liu and William W. Cohen and Xinghua Lu},
    title     = {{PubMedQA}: A dataset for biomedical research question answering},
    booktitle = {Proceedings of the 2019 Conference on Empirical Methods in Natural Language Processing and the 9th International Joint Conference on Natural Language Processing ({EMNLP-IJCNLP})},
    year      = {2019},
    pages     = {2567--2577},
    address   = {Hong Kong, China},
    publisher = {Association for Computational Linguistics},
    url       = {https://aclanthology.org/D19-1259/}
}

@inproceedings{manakul-2023,
    author    = {Potsawee Manakul and Adian Liusie and Mark Gales},
    title     = {{SelfCheckGPT}: Zero-resource black-box hallucination detection for generative large language models},
    booktitle = {Proceedings of the 2023 Conference on Empirical Methods in Natural Language Processing},
    year      = {2023},
    pages     = {9004--9017},
    address   = {Singapore},
    publisher = {Association for Computational Linguistics},
    url       = {https://aclanthology.org/2023.emnlp-main.557/}
}

@misc{otter-nd,
    author = {{Otter.ai}},
    title  = {Automated slide capture overview},
    year   = {n.d.},
    url    = {https://help.otter.ai/hc/en-us/articles/5093321813911-Automated-Slide-Capture-Overview},
    note   = {Accessed 25 Nov 2026}
}

@inproceedings{radford-2023,
    author    = {Alec Radford and Jong Wook Kim and Tao Xu and Greg Brockman and Christine McLeavey and Ilya Sutskever},
    title     = {Robust speech recognition via large-scale weak supervision},
    booktitle = {Proceedings of the 40th International Conference on Machine Learning},
    series    = {Proceedings of Machine Learning Research},
    year      = {2023},
    volume    = {202},
    pages     = {28492--28518},
    publisher = {PMLR},
    url       = {https://proceedings.mlr.press/v202/radford23a.html}
}

@article{robertson-zaragoza-2009,
    author  = {Stephen E. Robertson and Hugo Zaragoza},
    title   = {The probabilistic relevance framework: {BM25} and beyond},
    journal = {Foundations and Trends in Information Retrieval},
    year    = {2009},
    volume  = {3},
    pages   = {333--389},
    doi     = {10.1561/1500000019}
}

@article{sayers-2022,
    author  = {Eric W. Sayers and Evan E. Bolton and J. Rodney Brister and Kathi Canese and Jessica Chan and Donald C. Comeau and Ryan Connor and Kathryn Funk and others},
    title   = {Database resources of the {National Center for Biotechnology Information}},
    journal = {Nucleic Acids Research},
    year    = {2022},
    volume  = {50},
    number  = {D1},
    pages   = {D20--D26},
    url     = {https://pubmed.ncbi.nlm.nih.gov/34850941/}
}

@article{seifi-seyfi-2026,
    author  = {Ali Seifi and Ali Seyfi},
    title   = {Hallucination rate of peer-reviewed citations generated by large language models in neurocritical care},
    journal = {Critical Care Explorations},
    year    = {2026},
    volume  = {8},
    number  = {9},
    pages   = {e1474},
    url     = {https://pmc.ncbi.nlm.nih.gov/articles/PMC13506236/}
}

@article{tu-2025,
    author  = {Tao Tu and Mike Schaekermann and Anil Palepu and Khaled Saab and Jan Freyberg and Ryutaro Tanno and Amy Wang and Brenna Li and Mohamed Amin and Yong Cheng and Elahe Vedadi and Nenad Tomasev and Shekoofeh Azizi and Karan Singhal and others},
    title   = {Towards conversational diagnostic artificial intelligence},
    journal = {Nature},
    year    = {2025},
    volume  = {642},
    number  = {8067},
    pages   = {442--450},
    url     = {https://www.nature.com/articles/s41586-025-08866-7}
}

@inproceedings{xiong-2024,
    author    = {Guangzhi Xiong and Qiao Jin and Zhiyong Lu and Aidong Zhang},
    title     = {Benchmarking retrieval-augmented generation for medicine},
    booktitle = {Findings of the Association for Computational Linguistics: ACL 2024},
    year      = {2024},
    pages     = {6233--6251},
    address   = {Bangkok, Thailand},
    publisher = {Association for Computational Linguistics},
    url       = {https://aclanthology.org/2024.findings-acl.372/}
}

@article{zakka-2024,
    author  = {Cyril Zakka and Rohan Shad and Akash Chaurasia and Alex R. Dalal and Jennifer L. Kim and Michael Moor and Robyn Fong and Curran Phillips and Kevin Alexander and Euan Ashley and Jack Boyd and Kathleen Boyd and Karen Hirsch and Curtis Langlotz and Rita Lee and others},
    title   = {{Almanac}---retrieval-augmented language models for clinical medicine},
    journal = {NEJM AI},
    year    = {2024},
    volume  = {1},
    number  = {2},
    url     = {https://pubmed.ncbi.nlm.nih.gov/38343631/}
}

@inproceedings{zhong-2021,
    author    = {Ming Zhong and Da Yin and Tao Yu and Ahmad Zaidi and Mutethia Mutuma and Rahul Jha and Ahmed Hassan Awadallah and Asli Celikyilmaz and Yang Liu and Xipeng Qiu and Dragomir Radev},
    title     = {{QMSum}: A new benchmark for query-based multi-domain meeting summarization},
    booktitle = {Proceedings of the 2021 Conference of the North American Chapter of the Association for Computational Linguistics: Human Language Technologies},
    year      = {2021},
    pages     = {5905--5921},
    address   = {Online},
    publisher = {Association for Computational Linguistics},
    url       = {https://aclanthology.org/2021.naacl-main.472/}
}

@misc{zoom-rtms-nd,
    author = {{Zoom Video Communications}},
    title  = {Realtime Media Streams developer documentation},
    year   = {n.d.-a},
    url    = {https://developers.zoom.us/docs/rtms/},
    note   = {Accessed 25 Nov 2026}
}

@misc{zoom-ai-nd,
    author = {{Zoom Video Communications}},
    title  = {Asking in-meeting questions with {AI}},
    year   = {n.d.-b},
    url    = {https://support.zoom.com/hc/en/article?id=zm_kb&sysparm_article=KB0057748},
    note   = {Accessed 25 Nov 2026}
}

@techreport{krippendorff2011alpha,
  author      = {Krippendorff, Klaus},
  title       = {Computing {Krippendorff}'s Alpha-Reliability},
  institution = {Annenberg School for Communication,
                 University of Pennsylvania},
  year        = {2011},
  url         = {https://www.asc.upenn.edu/sites/default/files/2021-03/Computing%20Krippendorff%27s%20Alpha-Reliability.pdf}
}

\appendix
\clearpage\section*{A. Worked Examples and Routing}\label{a.-worked-examples-and-routing}

\textbf{Literature ask (archived held-out).}

\begin{quote}
\emph{Q:} How do you treat dementia patients, citing medpub?\\
\emph{A (body, excerpt):} \ldots Cognitive stimulation therapy (CST) has been associated with improved cognitive function and quality of life in individuals with mild to moderate dementia {[}3{]}. \ldots Educational summary for ECHO discussion; not clinical advice or a medical record.\\
\emph{Bibliography (excerpt):} \texttt{{[}3{]}:\ PMID\ 30336989\ \textbar{}\ …}
\end{quote}

The footnote resolves to a PMID in the retrieval record. The audit assigned full support to the displayed claim--citation pair (\hyperref[c.-citation-attribution-protocol-and-examples]{Appendix~C}).

\textbf{Speech vs.~slide conflict (SPEECH-18).} The transcript says \texttt{08:30}, and the slide shows \texttt{13:30}. The replay question asks for the start time the facilitator said to use. With the frame withheld, the transcript time appears in all three replies. With the frame included, all three replies give the slide time and attribute it to the facilitator. This example can be located by case ID in the released speech-recall JSONL alongside its frame count, arm, and repetition number.

\textbf{Zero-frame contrast (VIS-ZERO-01).} The question asks what is on screen right now. The run records no attached frames in either condition. The guard-on answer says no screen-share image is arriving and asks the participant to check screen sharing. With the guard disabled, the answer describes an application workspace despite the missing frame. Both output records and their labels are available in the public replay viewer.

\textbf{Focus rules (sketch).} Slide/``on screen'' \(\rightarrow\) attach up to 3 timestamped frames. ``What did \ldots say'' / speech recall \(\rightarrow\) withhold frames. Treatment/PubMed/guideline lexemes \(\rightarrow\) literature RAG (Humans{[}Mesh{]}, abstract rerank, top 5). ``Last session''/prior ECHO \(\rightarrow\) BM25+embedding over de-identified chunks. Availability gate runs before VL draft.

\textbf{Speech pipeline (offline check).} As a separate offline check, we benchmarked ASR and diarization on three de-identified recorded sessions (about 165 minutes). Removing a restrictive speaker-count setting in the pyannote pass reduced word-weighted diarization error from 19.2\% to 8.1\%. We identified DiariZen as more robust to overlapping speech. These checks are not part of the live meeting path.

Routing baselines (\hyperref[tab:6]{Table~\ref*{tab:6}}). Full prediction tables and category-derived gold files are in evaluation/routing\_comparison/ (python3 run\_routing\_baselines.py; -\/-skip-llm for CPU-only).

\section*{B. Open-Source Release, Demo Access, and Reproducibility}\label{b.-open-source-release-demo-access-and-reproducibility}

\textbf{Release (MIT code).}
The \href{https://github.com/238Plutonium/echo-ai-naacl-submission}
{release repository} contains the sanitized meeting bot, PubMed
website, replay fixtures, and evaluation artifacts. The release
excludes Zoom credentials and institutional prior-session indexes.

\textbf{Live demo / video.}
\href{https://chive-shrouded-gag.ngrok-free.dev/chat.html}{PubMed chat};
\href{https://www.youtube.com/watch?v=WwFCYDoYzm8}{screencast (2:09)}

\textbf{Hardware and settings.}
The local GPU deployment uses Whisper large-v3, BGE-M3,
Qwen2.5-VL-3B-Instruct, and Qwen3-4B-Instruct-2507. The meeting
bot uses Node.js 22+ and an HTTPS tunnel for RTMS. The uniqueness
cutoff is 0.012. Private retrieval uses
\texttt{PRIVATE\_RAG\_BM25\_K=100} and
\texttt{PRIVATE\_RAG\_EMBEDDING\_K=3}. ECHO-AI uses up to five
reranked PubMed abstracts and three frames captured at or before
the question time.

\textbf{Replay without Zoom.}
From the repository root, run
\texttt{python3 evaluation/verify\_results.py} to check the published
artifact counts. To generate new answers, follow
\href{https://github.com/238Plutonium/echo-ai-naacl-submission/blob/main/meeting-bot/quick_start.md}
{\nolinkurl{meeting-bot/quick_start.md}}, set
\texttt{DEMO\_REPLAY\_ENABLED=true}, and run
\texttt{npm run demo:replay} from \texttt{meeting-bot/}.
The driver resets a synthetic stream, injects a fixture image
and transcript turns, and submits the question.

\textbf{Inspecting individual cases.}
The \href{https://github.com/238Plutonium/echo-ai-naacl-submission/tree/main/evaluation/recorded_replay}
{recorded replay viewer} shows paired zero-frame outputs without
requiring model services. Each pair shares a case ID and question
and varies the guard setting. The underlying JSONL records answer
text, attached-frame counts, and latency. For the speech-recall
ablation, compare the included and withheld arms in
\href{https://github.com/238Plutonium/echo-ai-naacl-submission/tree/main/evaluation/speech_recall_ablation}
{\nolinkurl{evaluation/speech_recall_ablation/}}, grouping repetitions
by case before calculating token-mention rates.

\textbf{Rating materials.}
Five human experts on the ECHO team evaluated 25 candidate answers. We excluded blank and
N/A ratings, averaged the numeric ratings within each reviewer,
and weighted the five reviewer means equally. Given the high-stakes and high-risk nature of healthcare, the human evaluation questionnaire explicitly instructed reviewers to assign the lower score when uncertain between two rating levels to avoid overstating the system's utility. The average score across the four LLM judges (3.77/5) was higher than that of the human experts (3.36/5), which is consistent with the conservative human evaluation protocol. The same five reviewers contributed to the inter-annotator agreement analysis (Section~\ref{sec:iaa}).

\textbf{Inter-annotator agreement by question type.}
Literature questions account for 70 of the 75 answer--dimension
pairs scored by all five annotators. The slide and other categories
have two and three shared units, respectively.

\begin{table}[t]
\centering
\small
\setlength{\tabcolsep}{3pt}
\begin{tabular}{@{}lrrrr@{}}
\toprule
Task & Items & Units & Interval $\alpha$ & Ordinal $\alpha$ \\
\midrule
Literature & 22 & 70 & 0.236 & 0.279 \\
Slide      &  2 &  2 & $-0.078$ & $-0.085$ \\
Other      &  1 &  3 & 0.222 & 0.222 \\
\bottomrule
\end{tabular}
\caption{Inter-annotator agreement by question type. Units are
answer--dimension pairs scored by all five annotators.}
\label{tab:iaa-by-task}
\end{table}

\section*{C. Citation Attribution Protocol and Examples}\label{c.-citation-attribution-protocol-and-examples}

\textbf{Protocol.} Judge each body assertion--PMID pair against the cited abstract, excluding bibliography lines. Precision averages over pairs and recall counts statements with at least one citation meeting the threshold. At partial or full support (attr\(\geq 0.5\)), precision is \textbf{0.72 (82/114)}. The table abbreviation attr denotes the judge's attribution score. In this audit, partial support means the abstract supports some of the claim, and full support means it supports the complete claim. Each claim--citation pair is scored separately, so a statement with multiple citations contributes multiple pairs. The Qwen3-4B-

Instruct-2507 judge runs at temperature~0. The \path{evaluation/citation_faithfulness/} package provides the scores and documented examples.

\textbf{Full support (1).} ``CST has been associated with improved cognitive function \ldots'' \(\rightarrow\) PMID~30336989.

Partial 0.5. Sleep-hygiene claim PMID 33683929 (human insomnia review). 60/114 instances score 0.5. These scores count as support at the 0.5 threshold.

\textbf{Lexical screen.} A separate lexical screen finds support for 14/132 pairs (\path{evaluation/claim_level_audit/}).
 

\end{document}